\documentclass[11pt]{article}
\usepackage[preprint]{acl}
\usepackage{times,latexsym}
\usepackage[T1]{fontenc}
\usepackage[utf8]{inputenc}
\usepackage{microtype,inconsolata}
\usepackage{amsmath,amssymb,booktabs,array,graphicx}
\usepackage{tikz}
\definecolor{ink}{HTML}{192F47}
\definecolor{teal}{HTML}{00685D}
\definecolor{foam}{HTML}{E4F4F0}
\definecolor{rust}{HTML}{94421F}
\definecolor{linecol}{HTML}{9BABB8}
\hypersetup{pdftitle={Right Rows, Wrong Rule? Testing Text-to-SQL Filters by Recombining Observed Values},pdfauthor={Zhiyang Niu, Shirong Cai, Weinan Zhang, Shuhan Qi, Jiajia Zhang}}
\newcommand{\done}{\hfill$\square$}
\newcommand{\tb}{\small\setlength{\tabcolsep}{4pt}\renewcommand{\arraystretch}{1.09}}
\title{Right Rows, Wrong Rule? Testing Text-to-SQL Filters\\by Recombining Observed Values}
\author{%
\large Zhiyang Niu$^{1}$\quad Shirong Cai$^{1}$\quad Weinan Zhang$^{2}$\quad
Shuhan Qi$^{1}$\quad Jiajia Zhang$^{1,*}$\\[4pt]
\normalfont\normalsize $^{1}$Harbin Institute of Technology, Shenzhen, China\\
\normalfont\normalsize $^{2}$Harbin Institute of Technology, Harbin, China\\[2pt]
\normalfont\small $^{*}$Corresponding author\enspace\texttt{zhangjiajia@hit.edu.cn}}
\begin{document}
\maketitle

\begin{abstract}
Program execution is widely used to evaluate how well models translate natural language into code. In text-to-SQL, however, two queries can return the same answer and select exactly the same rows on a given table while applying different rules. How much additional evidence would establish that the rules agree? For conjunctions of column intervals, we derive the minimum number of extra rows needed to certify agreement on all recombinations of observed column values and construct a test set of that size. A test row can expose an omitted condition only if it violates that condition alone. For WikiSQL questions with at least one qualifying recombination, adding at most ten rows per question reveals 348 filter errors invisible on the original tables. When we change how a parser links numbers to columns, answer accuracy understates the improvement, rising only half as much as filter agreement across recombinations. A benchmark tests a linguistic distinction only to the extent that its data make that distinction matter to the result.
\end{abstract}

\section{Introduction}

Translating a question into a program lets a user ask it again as the data change. Text-to-SQL benchmarks commonly assess whether a parser captured the user's intent by running its query on the original table.

Two queries can return the same answer and select exactly the same rows for different reasons. A table that hides a mistake this way can also hide the progress a parser makes by correcting it.

\begin{figure}[t]
\centering
\begin{tikzpicture}[x=1cm,y=1cm,every node/.style={font=\small\sffamily,text=ink}]
\foreach \xx/\lab in {1.10/Team,3.02/Wins,4.35/Byes,6.20/Origin}{
\node[font=\small\sffamily\bfseries] at (\xx,3.44) {\lab};}
\draw[linecol] (0,3.18)--(7.46,3.18);
\fill[foam] (0,1.55) rectangle (7.46,2.10);
\foreach \yy/\aa/\bb/\cc in {2.90/Coleraine/12/Source,2.37/Sandford/10/Source,1.82/Coleraine/10/One edit}{
\node at (1.10,\yy) {\aa};
\node at (3.02,\yy) {\bb};
\node at (4.35,\yy) {0};
\node at (6.20,\yy) {\cc};}
\draw[teal,thick] (2.75,1.62) rectangle (3.29,2.02);
\node[anchor=west] at (0,1.05) {\textbf{A}\quad Coleraine with wins $<12$};
\node[anchor=west] at (0,.43) {\textbf{B}\quad Coleraine with byes $>0$};
\node[anchor=east,text=teal,font=\small\sffamily\bfseries] at (7.46,1.05) {Edit separates};
\node[anchor=east,text=rust,font=\small\sffamily\bfseries] at (7.46,.43) {No test separates};
\end{tikzpicture}
\caption{The same substitution of \emph{underaine} for \emph{Coleraine} in two predictions. We show three columns and two of eight original rows. All eight teams have zero byes. Only A can expose the substitution with observed values.}
\label{fig:coleraine}
\end{figure}

In Figure~\ref{fig:coleraine}, a parser twice misreads the team name \emph{Coleraine} as \emph{underaine}. Fixing the name leaves both selections empty. In A, giving Coleraine the ten wins recorded for Sandford would make only the corrected query select the team. In B, every team has zero byes. No recombination of observed values can make the name matter.

Given two queries, we can search for a counterexample \citep{spot}. A benchmark designer can also prepare test databases in advance \citep{denotations,distilled}. \emph{What is the smallest set of rows we can add once to certify filter agreement for every future prediction?}

For conjunctions of column intervals, we derive the exact minimum over recombinations of observed values and construct a test set that attains it. A row can expose an omitted condition only if it violates that condition alone. When some combination qualifies, we need only test the boundaries the table leaves unchecked. Otherwise, any untested row could be the only one a competing filter accepts.

For WikiSQL questions with a qualifying recombination \citep{wiki}, at most ten extra rows per question expose 348 filter errors despite exact agreement on the original rows. In a separate test on questions with two numerical conditions, changing how a parser links numbers to columns improves answer accuracy only half as much as filter agreement across recombinations. A correction becomes visible only when the data let the corrected condition change a decision.

\section{Filter agreement beyond the source table}
\label{sec:audit}

\paragraph{Evaluation protocol.}
How often do matching answers and rows conceal a filter error? We replay published predictions from WikiSQL-Transformer \citep{beam} and NLTODB \citep{sketch} on all 15,878 test questions and from the Transformer on 8,421 development questions. We compare SQLite result lists, counting execution failures as errors. For matching answers we compare row identifiers before projection or aggregation, since different records can yield the same maximum.

Among predictions matching both answers and rows, we examine those with different sets of (column, operator, value) triples after value binding. We vary the rows while keeping each query fixed (Appendix~\ref{app:audit}).

\paragraph{Recombination.}
Let $D_i$ contain the distinct values in column $i$ in SQLite order. The product $D=\prod_i D_i$ contains the distinct source rows $T$ and all recombinations. A row is positive if the reference accepts it. Varying columns independently can produce implausible records. The domain specifies which distinctions the test can detect.

WikiSQL filters conjoin single-column comparisons. Each accepts an interval of ranks, a property we verify in SQLite. Intersecting intervals on the same column gives a box $B=\prod_i I_i$, with $I_i=D_i$ on unused columns. If any interval is empty, the filter rejects all of $D$. Two nonempty boxes agree exactly when all their intervals coincide. We can therefore audit two known filters without enumerating $D$.

\begin{table}[t]
\centering\tb
\begin{tabular*}{\columnwidth}{@{\extracolsep{\fill}}lrrr@{}}
\toprule
Reference accepts & Transformer & NLTODB & Dev\\
\midrule
A source row & $146/157$ & $97/107$ & $60/65$\\
Only new rows & $\mathbf{202/204}$ & $313/314$ & $103/103$\\
No row in $D$ & $\mathbf{4/184}$ & $4/216$ & $2/93$\\
\midrule
All & $352/545$ & $414/637$ & $165/261$\\
\bottomrule
\end{tabular*}
\caption{Among predictions with matching answers and rows but different bound conditions, counts that disagree on some recombination. Dev uses the Transformer.}
\label{tab:main}
\end{table}

\paragraph{Two kinds of empty result.}
Of 8,574 matching Transformer test answers, 572 use different conditions. Checking row identifiers catches 27 of these. Recombination exposes 352 more errors, or 4.1\% of all matching answers. Requiring identical conditions would also penalize the remaining 193 predictions, which agree with the reference throughout $D$.

When both filters select no source rows, the two cases in Figure~\ref{fig:coleraine} predict sharply different outcomes (Table~\ref{tab:main}). If the reference accepts only new rows (A), the filters disagree on $D$ in 202 of 204 cases. If it accepts none (B), they disagree in just 4 of 184. The gap of 96.85 percentage points (95\% table bootstrap interval 94.14--99.01) persists within tables contributing to both groups, for a second parser and on development (Appendix~\ref{app:audit}).

In all 180 cases where both filters reject every combination, the prediction contains a condition that no observed value in its column satisfies. Like the requirement of a bye in B, that condition makes every other choice immaterial on $D$.

\paragraph{From a counterexample to a test suite.}
Given two unequal boxes that share a positive source row, we can separate them by changing one cell to a value accepted by just one interval. Even without a shared positive, one edit often suffices, as in A. Overall, one edit exposes 349 of 352 Transformer disagreements and all 414 NLTODB disagreements. The other three require two edits (Appendix~\ref{app:controls}).

Choosing the cell this way requires seeing the prediction. Which rows can a benchmark prepare in advance to test every future filter in the class?

\section{A minimum set of additional tests}
\label{sec:theorem}
A benchmark designer knows the reference. A future parser supplies a fixed filter, and the evaluator observes only whether it accepts each test row. The same tests must distinguish the reference from \emph{every} filter in the class that disagrees somewhere on $D$.

To identify a nonempty box from scratch, \citet{teaching} use two opposite corners as positives and one negative just beyond each face that can expand. Here the reference $B$ already labels the source rows $T$. These can cover all endpoints without containing either corner. We seek the fewest extra rows that force every box matching all labels to agree with $B$ on $D$ (Figure~\ref{fig:grid}).

\begin{figure}[t]
\centering
\begin{tikzpicture}[x=.68cm,y=.68cm,every node/.style={font=\small\sffamily,text=ink}]
\fill[foam] (.62,.62) rectangle (3.38,3.38);
\draw[teal,thick] (.62,.62) rectangle (3.38,3.38);
\foreach \x in {0,1,...,4}{
  \pgfmathtruncatemacro\lbl{\x+1}
  \node[font=\footnotesize\sffamily] at (\x,-.56) {\lbl};
  \node[font=\footnotesize\sffamily] at (-.56,\x) {\lbl};
  \foreach \y in {0,1,...,4}{\fill[linecol] (\x,\y) circle (1.1pt);}}
\foreach \x/\y in {1/1,2/2}{\fill[ink] (\x,\y) circle (3.3pt);}
\foreach \x/\y in {0/3,4/1,3/0,4/4}{
\draw[ink,line width=1.15pt] (\x-.13,\y-.13)--(\x+.13,\y+.13) (\x-.13,\y+.13)--(\x+.13,\y-.13);}
\draw[teal,line width=1.2pt,fill=white] (3,3) circle (4.1pt);
\draw[rust,line width=1.2pt,fill=white] (.79,3.79) rectangle (1.21,4.21);
\fill[ink] (5.22,3.90) circle (3.3pt);
\draw[ink,line width=1.15pt] (5.09,2.98)--(5.35,3.24) (5.09,3.24)--(5.35,2.98);
\draw[teal,line width=1.2pt,fill=white] (5.22,1.93) circle (4.1pt);
\draw[rust,line width=1.2pt,fill=white] (5.01,.08) rectangle (5.43,.50);
\node[anchor=west] at (5.63,3.90) {Source positive};
\node[anchor=west] at (5.63,3.11) {Source negative};
\node[anchor=west,font=\small\sffamily\bfseries,text=teal] at (5.63,1.93) {Add $(4,4)$};
\node[anchor=west] at (5.63,1.29) {Both upper ends};
\node[anchor=west,font=\small\sffamily\bfseries,text=rust] at (5.63,.29) {Add $(2,5)$};
\node[anchor=west] at (5.63,-.35) {Top edge};
\end{tikzpicture}
\caption{The reference accepts ranks 2 to 4 in both columns. One positive $(4,4)$ covers both missing endpoints ($p=1$). Only the top edge needs a negative ($n=1$). The row $(5,5)$ violates both upper bounds. The new row $(2,5)$ isolates the second.}
\label{fig:grid}
\end{figure}

\paragraph{Positive evidence.}
For $B\ne\varnothing$, write $I_i=[a_i,b_i]$ in ranks. For each column, even unused ones, count distinct endpoints in $\{a_i,b_i\}$ absent from positives in $T$. Let $p$ be the largest of these counts across columns. It is at most two.

\paragraph{Negative evidence.}
Extend one end of one interval by one rank, wherever possible. The newly accepted rows form a strip in which every other coordinate stays inside its interval. Let $n$ count the strips containing no source row.

\paragraph{Theorem 1.}
\emph{Against all boxes, including the empty set, the minimum number of additional rows is}
\[
 m_T(B)=
 \begin{cases}
 p+n & B\ne\varnothing,\\
 |D|-|T| & B=\varnothing .
 \end{cases}
\]
\emph{A nonempty box restricting $d$ columns needs at most $2d+2$ additions, even if a rival can use every column.}

\paragraph{Proof.}
Every endpoint must appear in a positive row. Otherwise deleting that endpoint leaves all tested labels unchanged. Deletion can yield the empty box. A row supplies at most one endpoint per column. Conversely, distribute the missing endpoints of each column across $p$ new rows and fill spare entries with arbitrary values in its interval. Any box passing these positives and the source checks now contains $B$.

Each strip needs a negative row because expanding just that endpoint changes no other labels. The strips are disjoint, so the $n$ missing negatives require separate rows. One per strip suffices since every strict enlargement contains at least one strip. Only restricted columns contribute strips, at most two each.

If $B$ is empty, every untested row leaves a singleton box consistent with all labels. Testing all remaining rows suffices.\done

\paragraph{Test cost on WikiSQL.}
For the 15,199 WikiSQL test questions with a qualifying recombination, reusing the table halves the median number of extra rows from four to two. None needs more than ten. We independently verify minimality on 27,508 small instances (Appendix~\ref{app:sparse}).

For the other 679 questions the median rises to 39,995. In Figure~\ref{fig:coleraine}A, one edit exposes the name error and two extra rows suffice to test every candidate. In B, the bye condition alone establishes agreement for the two known filters, yet ruling out every singleton by execution takes 1,592 extra rows. Even restricting candidates to four or fewer equalities gives a median lower bound of 2,288 across the 679 questions (Appendix~\ref{app:sparse}).

\section{What do the additional tests detect?}
\paragraph{Boundary tests and random sampling.}
For each nonempty reference we construct a minimum suite from the reference and table alone. Running both filters on these rows exposes all 348 Transformer disagreements found by interval comparison in the first two groups of Table~\ref{tab:main}. The other 13 pairs in these groups agree on $D$. For the four disagreements with empty references, we separately check a positive row from each prediction.

How much does the choice of rows matter? At the same budget, uniform sampling would detect 62.4 of the 348 errors in expectation. Matching the counts of positive and negative tests per question raises this to 261.3 (Table~\ref{tab:budget}, Appendix~\ref{app:controls}).

\begin{table}[t]
\centering\tb
\begin{tabular*}{\columnwidth}{@{\extracolsep{\fill}}lrrr@{}}
\toprule
Prediction vs.\ reference & Uniform & Matched & Suite\\
\midrule
Too restrictive & 21.5 & 158.6 & 161\\
Too permissive & 13.6 & 8.2 & 80\\
Both types of error & 27.4 & 94.5 & 107\\
\midrule
Transformer test & 62.4 & 261.3 & 348\\
NLTODB test & 80.7 & 374.7 & 410\\
Transformer dev & 32.8 & 136.9 & 163\\
\bottomrule
\end{tabular*}
\caption{Disagreements detected at the same budget. Uniform and label-matched columns give expectations. The first three rows break down the Transformer test results. Totals use unrounded probabilities.}
\label{tab:budget}
\end{table}

Matching labels nearly closes the gap for overly restrictive filters but catches only one in ten overly permissive filters in expectation. Of the 80 such predictions, 77 omit a reference field. Dropping one condition leaves every positive unchanged. A negative violating two conditions still fails the other, as at $(5,5)$ in Figure~\ref{fig:grid}. A boundary test makes the omitted condition decisive by satisfying all the others.

\paragraph{Measuring parser improvement.}
Can a parser correct an error without getting credit? On 517 questions with two numerical conditions, we change only how the parser links numbers to columns \citep{conditions}. Both variants receive gold column names and share a comparison classifier. One uses word distance. The other learns from local matches and clause boundaries on 2,333 training questions. Neither sees the rows (Appendix~\ref{app:link}).

For \emph{11 golds and bronzes over 2} (test question 7601), distance assigns 11 to bronze and 2 to gold. The learned linker corrects both assignments. Neither query selects a team. Take a team with 11 gold, 5 silver and 2 bronze medals. Changing silver to 3 and bronze to 4 preserves the total and uses observed values. Only the learned linker now selects the team.

The gain in filter agreement on $D$ is twice the gain in answer accuracy (Table~\ref{tab:link}), a difference of 1.74 percentage points (95\% table bootstrap interval 0.59--3.09). Both patterns from Figure~\ref{fig:coleraine} recur. When only new rows qualify (A), the linkers tie on source selections but the learned linker gains seven matches on $D$. When none qualify (B), the learned linker corrects 13 sets of conditions. In 11 of these cases the original filter already agreed with the reference throughout $D$. The two gains in agreement offset two losses.

Thus, crediting every corrected condition would overstate the improvement, while crediting only changed answers would understate it. Testing the filter on $D$ counts corrections that change which rows can qualify using the values available to the benchmark.

\begin{table}[t]
\centering\tb
\begin{tabular*}{\columnwidth}{@{\extracolsep{\fill}}lrrrrr@{}}
\toprule
Criterion & Dist. & Learned & New & Lost & Net\\
\midrule
Answer & 475 & 484 & 12 & 3 & $+9$\\
Source rows & 474 & 484 & 13 & 3 & $+10$\\
All rows in $D$ & 458 & 476 & 20 & 2 & $\mathbf{+18}$\\
Conditions & 434 & 465 & 31 & 0 & $+31$\\
\bottomrule
\end{tabular*}
\caption{Changing only the number-to-column linker on 517 questions. New and Lost count matches gained and lost when moving from distance to learned linking. Both parsers use the gold projection and aggregation.}
\label{tab:link}
\end{table}

\section{Related work}
A spurious program can pass a single denotation check. \citet{consistency} test the same utterance across several scenes. In text-to-SQL, \citet{edit} measure how query edits affect execution and structural match. We ask when editing a filter can change which rows qualify.

Fictitious tables distinguish logical forms \citep{denotations}. Mutation testing and distilled databases target neighboring queries \citep{shah,distilled}. \citet{spot} seek a database separating two given queries. We can compare known filters directly through their intervals. To test future predictions by row membership alone, a benchmark needs examples that uniquely identify the target \citep{unique}. We give the minimum number of additions to a given table for interval conjunctions on $D$.

\section{Conclusion}
Restoring the name Coleraine changes which rows can qualify in Figure~\ref{fig:coleraine}A. In B the same correction has no effect on any recombination because every team has zero byes. Checking every original row misses this difference. For interval conjunctions, the table tells us exactly how many more rows we need to establish agreement across recombinations. On WikiSQL, these tests expose omissions that random rows often miss and reveal improvements that answer accuracy overlooks.

\section*{Limitations}
The product $D$ excludes new values and can admit implausible records. Changing wins independently of losses can violate a schedule constraint. Additional constraints can eliminate a distinguishing row \citep{plus}. We measure agreement with the annotated filter. Equivalence on $D$ leaves speaker intent unresolved.

The guarantee assumes a fixed conjunction of interval restrictions and access to row membership. It does not cover reparsing, joins, projection or aggregation. The full box class includes rivals beyond WikiSQL's grammar. Narrower classes may need fewer tests. Appendix~\ref{app:numeric} studies constrained assignments on a different domain.

Our rates describe two prediction files on one English benchmark. Only the linker comparison supplies gold headers and restricts questions to a numerical subset (3.26\% of test). The error mix and frequency of empty selections may differ on other systems and benchmarks.

\section*{Ethical considerations}
Our supplement contains code and measurements derived from public data and predictions. Recombined rows are synthetic and should never be presented as facts.

\section*{Acknowledgments}
We used AI assistance for brainstorming, writing, and code development.

\bibliography{refs}
\clearpage
\appendix
\section{Audit protocol}
\label{app:audit}
\paragraph{Inputs.}
WikiSQL has 5,069 test and 2,630 development tables. Of 1,582 test references selecting no original row, 1,559 use a field declared numeric. Of the 1,582, 903 accept some recombination and 679 accept none.

We check file lengths and hashes and use the published ordering because prediction files lack IDs. WikiSQL-Transformer (\texttt{beam}, \texttt{f8825b7}) has 4,638 development and 8,574 test matches, with 8,247 and 15,546 executable queries. NLTODB (\texttt{sketch}, \texttt{9456cd0}) has 7,125 test matches and 14,662 executable queries.

\paragraph{Scoring.}
We compare result lists in database order including duplicates and nulls. With no qualifying row, a projection returns an empty list, a count returns zero and other aggregates return a null. For membership we compare row identifiers selected by the filters. Following the WikiSQL evaluator, we lowercase strings and remove commas when converting numeric parameters. If conversion fails, we use the first numeric match when available. Repeated bindings on the same column use the last value. Effective filter agreement ignores the order and multiplicity of bound triples.

\paragraph{Verifying execution.}
We extract distinct values in SQLite order. For every interval used to construct a nonempty box we verify that SQLite accepts contiguous ranks. An empty interval or intersection suffices to establish that a product is empty. Every computed box reproduces its filter's decisions on all source rows. We preserve duplicates in answer and row checks and collapse them for testing a function.

We execute both predicates on a fresh table with the original column types. For nonempty references, agreement on the source and additions always coincides with box equality. For an empty reference we verify any disagreement at a positive corner of the prediction.

\paragraph{Example in Figure~\ref{fig:coleraine}.}
Test indices 12672 and 12673 (zero-based) are on table \texttt{2-17746037-11}. Their annotated answers are a count of zero and a null average. The respective references accept 120 and zero recombinations. Both predictions reject the entire product. The minimum additional costs against all boxes are two and 1,592. 

\paragraph{Uncertainty.}
For each contrast we draw whole tables with replacement, as many as occur in the relevant sample, and include all of each drawn table's questions. We recompute the paired difference of question-weighted proportions and report the 2.5th and 97.5th percentiles of 10,000 draws with seed 20270104. The intervals are conditional on the predictions and the selected comparisons. The full-split analysis extends a numerical pilot. The matched-table restriction, sampling controls, one-cell analysis and comparison of linker gains under recombination are exploratory.

\begin{table}[t]
\centering\tb
\begin{tabular*}{\columnwidth}{@{\extracolsep{\fill}}lrr@{}}
\toprule
Selection & Only new & None\\
\midrule
Primary & 202/204 & 4/184\\
Same projection and aggregate & 119/121 & 3/96\\
No text in numeric fields & 186/187 & 4/109\\
Numeric filters only & 67/68 & 2/108\\
Raw conditions & 202/207 & 4/186\\
Allow different answers & 250/252 & 4/217\\
Tables in both groups & 25/25 & 0/27\\
\bottomrule
\end{tabular*}
\caption{Sensitivity of Table~\ref{tab:main} on Transformer test predictions with no qualifying source row. Columns separate references accepting some new row from those accepting none. Each row changes one selection criterion.}
\label{tab:robust}
\end{table}

\paragraph{Sensitivity.}
In Table~\ref{tab:robust}, numeric filters require a nonempty list of numeric reference conditions. Raw comparison uses lowercased strings before binding. Every row retains the source selection check. On tables represented in both groups, NLTODB gives 67/67 versus 2/52 on 48 tables. Transformer development gives 21/21 versus 1/17 on 14 tables.

\section{Verifying the costs}
\label{app:sparse}
\paragraph{Exact minima.}
On grids of sizes $(1)$, $(4)$, $(2,3)$, $(3,3)$ and $(2,2,2)$, we enumerate all boxes including the empty set. For each target, assign cost zero to subsets distinguishing it from all rivals. Process the rest in decreasing size, assigning one plus the minimum cost after adding a point. In all 27,508 target--source pairs the construction identifies the target at this minimum cost.

\paragraph{Four equalities.}
Suppose the reference rejects all recombinations. Fix a set $J$ of at most four columns. Let $E_i$ contain the observed values isolatable by one equality after binding. Every tuple in $\prod_{i\in J}E_i$ absent from the source projection yields a rival, the conjunction matching that tuple. It rejects the source and accepts at least one recombination. Any new row eliminates at most one of these rivals for this fixed $J$. Maximizing the missing tuple count over $J$ gives the reported lower bound. This class permits arbitrary bindable observed values, including values absent from the question.

\paragraph{Aggregate cost.}
Reusing source labels reduces the total cost for all 15,199 nonempty references from 63,675 to 39,153 additions. Of these references, 11,370 need at most two new rows. We count per question at fixed $D$.

\section{Detection controls}
\label{app:controls}
\paragraph{Sampling.}
For a prediction $C$ agreeing on all source rows and a nonempty reference $B$, let $N=|D|-|T|$ and $L=|B\mathbin{\triangle}C|$. Uniform sampling of $k$ distinct new rows misses all disagreements with probability
\[
 M(N,L,k)=\binom{N-L}{k}\big/\binom Nk.
\]
Set $k=p+n$. For the label-matched control write $N_+=|B\setminus T|$ and $N_-=N-N_+$. Its miss probability is
\[
 M(N_+,|B\setminus C|,p)\,M(N_-,|C\setminus B|,n).
\]
We obtain both differences from intersection and box volumes and sum detection probabilities over questions.

Table~\ref{tab:budget} covers predictions with different bound condition sets, matching answers and source rows, and a nonempty reference. Of 361, 421 and 168 pairs respectively, 13, 11 and five agree on $D$. For the 348 detectable Transformer test pairs, the median suite size is three.

\paragraph{Distance to disagreement.}
Intersect $B$ with each possible violation of a lower or upper bound of $C$. The union gives $B\setminus C$ (all of $B$ if $C$ is empty). Repeat in reverse. To reach a nonempty piece from a source row, move only coordinates outside it to the nearest allowed ranks. Minimize over rows and pieces and verify in SQLite. Enumeration checks 8,442 small grid cases. On development one edit suffices for 164 of 165 distinguishable pairs.

\section{Controlled linker comparison}
\label{app:link}
\paragraph{Data.}
We use the Salesforce WikiSQL Parquet conversion and verify selected question strings and table identifiers against the SQLite release by split index. We require exactly two unsigned numerical mentions, allowing thousands separators and decimals, matching the two distinct annotated condition values, with distinct column names. This gives 2,333 training, 372 development and 645 test questions. For evaluation we require both columns to be declared numeric and all their cells to parse as numbers after removing commas. This leaves 299 development questions on 212 tables and 517 test questions on 375 tables. The table sets are disjoint.

\paragraph{Shared classifier.}
For each mention, take up to five whitespace tokens before and four after, stopping at the other mention. Replace the target by a shared marker. We use lowercased character 3--5-gram TF--IDF with sublinear term frequencies and minimum document frequency two. Logistic regression with $C=10$ predicts the comparison operator. Both linkers use the resulting number and operator pairs.

\paragraph{Column assignment.}
Distance sums the reciprocal distance to the nearest occurrence of each distinct alphabetic header word around its assigned number, with absent words scoring zero. The learned linker uses this feature and header overlaps on each side in windows of 1, 2, 3, 4, 6, 9 and 14 words. It includes indicators for the nearest six positions on each side and versions confined to the current clause. The overlap features remove one-letter words and strip trailing \emph{s}. Clause boundaries use conjunctions, relative markers, commas and semicolons.

We train logistic regression without an intercept ($C=1$) on differences of the two assignments' feature sums, using both orders. Both regressions allow 1,000 iterations. Ties within $10^{-9}$ favor alphabetical column order. Training excludes cells.

\paragraph{Paired evaluation.}
With native SQLite values, the test gain on $D$ is 3.48 points [1.72, 5.44]. Matching conditions adds 2.51 points [1.31, 3.92]. On development, matches rise from 255 to 274 on $D$ and 268 to 280 on answers, a gain difference of 2.34 points [0.93, 4.20].

Where only new rows qualify, both linkers pass 172/180 source checks. Recombination separates them (157 vs.\ 164). Among 145 empty references, 11 of 13 corrections already agreed on $D$ before correction. Two losses offset the other two gains.

\section{Testing numerical assignments}
\label{app:numeric}
We now allow new cell values but restrict the rival filters to use the given thresholds. This changes both the domain and the candidate class of Theorem~1.

\paragraph{Theorem 2.}
\emph{Fix $d\geq2$ fields and distinct thresholds. Each rule pairs fields and thresholds bijectively and conjoins the resulting comparisons, choosing from $\{<,=,>\}$ at each field. The worst-case minimum number of labeled rows from scratch is $d$ over the reals, and over the integers with integer thresholds.}

\paragraph{Construction.}
Reindex fields so that the reference uses $t_1<\cdots<t_d$ in order. Choose $\epsilon$ equal to one third of the smallest adjacent gap. Make a positive $z$ with $z_i=t_i-\epsilon,t_i,t_i+\epsilon$ for $<,=,>$ respectively. For any assignment this row fixes the only possible operator at each field.

For each $i<d$ copy $z$ and change just field $i$ to $t_i$ for a strict comparison or $t_i-\epsilon$ for equality. The reference rejects the copy. A wrong assignment puts some larger $t_j$ at a field $i<d$. Both values tested at $i$ lie below $t_j$, so that candidate cannot change its answer.

For integers use $\epsilon=1$. The same copies work for $<$ and $=$. For $>$, $t_i+1$ might equal $t_j$. Instead, copy $z$ and set field $i$ to $t_d+1$. The reference still accepts this copy. No single comparison to $t_j$ accepts both $t_i+1\leq t_j$ and $t_d+1>t_j$.

\paragraph{Necessity.}
Consider the all-equality reference accepting only $t=(t_1,\ldots,t_d)$. If a suite omits $t$, it needs $2d$ negatives to eliminate the rivals replacing one equality by a strict comparison. Their accepting regions are disjoint.

If the suite includes $t$, consider every pair $i<j$. Swap their thresholds and use $x_i<t_j$ and $x_j>t_i$, keeping all other equalities. This rival accepts $t$. Every negative eliminating it changes only coordinates in $\{i,j\}$. Pick one changed coordinate per negative. These choices must meet every pair, which requires at least $d-1$ choices in addition to the positive test.\done

\paragraph{Theorem 3.}
\emph{Keep the same reference on real inputs. Allow a rival that ignores any reference field or assigns one of the given thresholds to each field with reuse. The worst-case minimum from scratch becomes $d+1$.}

Make the rejected copy for every field, holding any extra fields fixed. Passing the positive and every negative requires sensitivity to each reference field. A different threshold lies on the same side of both tested values, so the rule must use the correct threshold and the positive then determines its operator. This includes conjunctions of at most $d$ single-field comparisons with the given thresholds on a wider schema.

For the reference $x=t$, dropping equality $i$ forces a negative differing from $t$ only at $i$. These distinct negatives exhaust any suite of size $d$. Since $d\ge2$, each retains an unchanged coordinate. The rival $\bigwedge_i(x_i<t_i)$ rejects them all yet disagrees at $t$. Thus $d+1$ tests are necessary.\done

\paragraph{Checks on WikiSQL.}
Among the 517 numerical questions, 357 Transformer test answers match. Of these, 79 have different effective conditions and 77 also have matching source rows. We substitute the two constructed numerical coordinates in a copy of the first source row and keep the other columns fixed. The positive, the first two tests together and all three tests leave 11, five and zero of the 79 differences undetected. Seven of the 79 predictions use a new numerical threshold, including three that retain both reference fields.

This result uses a larger input domain than Table~\ref{tab:main}. The constructed positive uses a fractional coordinate on 374 questions and a negative coordinate on 97. Restricting each coordinate to the real interval between its observed extrema admits an identifying suite for 397 of 517 references against the 18 rules of Theorem~2. We check every region defined by the two thresholds using range endpoints, enclosed thresholds and intervening midpoints. For the other 120 the reference accepts no point in this domain and some rival does the same.

Executing the Transformer filters on this grid exposes 50 of the 79 differences, including all 48 with an admissible reference positive. A predicted threshold absent from the question can cut through one grid region, so these are detection counts. The guarantee covers only the 18 candidate rules.

\paragraph{Holding predictions fixed.}
Of the 77 predictions matching source rows, 30 disagree on $D$. The grid detects these and 18 more. All 18 involve text in numeric columns. Six already disagree on the source after conversion. Where stored and parsed values coincide, both tests flag the same 29 of 57. The three constructed rows expose all 77. In every case missed by the grid the reference accepts no point in range.

\end{document}